\documentclass[a4paper,twoside]{article}
\usepackage{epsfig}
\usepackage{subcaption}
\usepackage{calc}
\usepackage{amssymb}
\usepackage{amstext}
\usepackage{amsmath}
\usepackage{amsthm}
\usepackage{multicol}
\usepackage{pslatex}
\usepackage{apalike}
\usepackage{algorithm2e}
\usepackage[bottom]{footmisc}
\usepackage{hyperref}
\usepackage[capitalize]{cleveref}

\makeatletter
\DeclareRobustCommand\onedot{\futurelet\@let@token\@onedot}
\def\@onedot{\ifx\@let@token.\else.\null\fi\xspace}
\def\etal{\emph{et al}\onedot}

\def\ie{\emph{i.e}\onedot} 

\usepackage{siunitx} 
\usepackage{graphicx}
\usepackage{booktabs}
\usepackage{multirow}
\usepackage{mathabx}
\usepackage{csquotes}
\usepackage{xcolor}

\definecolor{highlight}{RGB}{15,45,179}

\newcommand{\vlm}{VLM\xspace}
\newcommand{\vlms}{VLMs\xspace}

\newcommand{\fvlms}{Vision Language Models\xspace}

\newcommand{\spcl}{ReferClearly\xspace}

\newcommand{\rsm}{f_\mathrm{RIS}}
\newcommand{\egm}{f_\mathrm{VLM}}

\newcommand{\qd}{Qwen3\xspace}
\newcommand{\qz}{Qwen2.5\xspace}
\newcommand{\gd}{Gemma~3\xspace}

\usepackage{pifont}

\usepackage{SCITEPRESS}

\begin{document}

\title{ReferClearly -- Enabling Referring Segmentation on Specialized Domains with Expressions from Reinforcement Learning Enhanced VLMs}

\author{\authorname{Tristan Piater\sup{1,2}\orcidAuthor{0009-0008-1938-6261}, Björn Barz\sup{1}\orcidAuthor{0000-0003-1019-9538}, Alexander Freytag\sup{1}\orcidAuthor{0000-0002-9041-1334}, Florian Sprick\sup{1}, and Joachim Denzler\sup{2}\orcidAuthor{0000-0002-3193-3300}}
\affiliation{\sup{1}Carl Zeiss AG, Jena, Germany}
\affiliation{\sup{2}Computer Vision Group, Friedrich Schiller University Jena, Germany}
\email{tristan.piater@zeiss.com}
}


\abstract{
    Although referring image segmentation made recently remarkable progress on natural images, it is still far from being solved for specialized domains where reliable referring expressions are missing.
    A popular approach for overcoming this lack of textual data consists in leveraging \fvlms (\vlms) to generate synthetic training expressions.
    However, \vlms are known for generating imprecise referring expressions and finetuning referring segmentation models with these off-the-shelf expressions leads to insufficient segmentation accuracies.
    To address this issue without requiring expensive human written expressions,
    we propose \emph{\spcl}.
    Our method adapts the \vlm with reinforcement learning to obtain more precise referring expressions.
    As a reward signal, \spcl uses the segmentation accuracy of the to-be-trained segmentation model.
    We then utilize these enhanced training expressions to finetune the downstream referring segmentation model on new domains.
    In extensive experiments, we demonstrate the effectiveness of our method on various specialized image domains.
    We find that aligning the \vlm leads to enhanced synthetic expressions and, hence, accuracy improvements in the
    referring segmentation model.
    In comparison to segmentation models pretrained on natural images only, \spcl improves segmentation accuracy by \num{20} percentage points on average.
    Compared against finetuning with off-the-shelf expressions, we observe an average increase
    of \num{11} percentage points.
}

\onecolumn \maketitle \normalsize \setcounter{footnote}{0} \vfill

\begin{figure}
    \centering
    \includegraphics[width=0.9\linewidth]{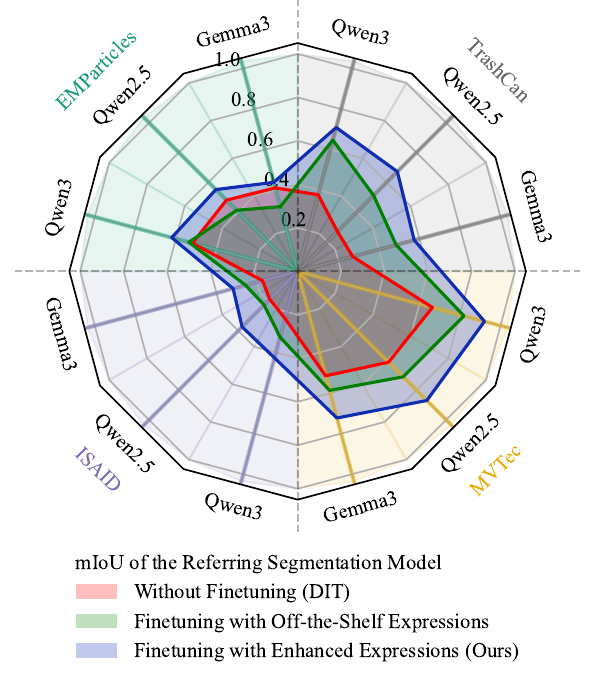}
    \caption{\spcl (blue) improves the referring segmentation accuracy measured as mIoU over baselines without finetuning the segmentation model (red) or finetuning with off-the-shelf generated expressions (green). This holds across multiple \vlms and segmentation datasets from specialized domains without human written expressions. Instead, we test with shared synthetic referring expressions leading to best accuracies on each model.}
    \label{fig:teaser}
\end{figure}

\section{Introduction}

Image segmentation is an important step in many image analysis pipelines.
Closed-set image segmentation tasks, like semantic~\cite{long2015fully}, instance~\cite{he2017mask}, or panoptic segmentation~\cite{Kirillov2018PanopticS}, have been intensively studied~\cite{li2024transformer}.
Despite providing excellent segmentation maps, these methods are limited to the predefined categories they have been trained on.
This hinders applications where the segmentation targets vary drastically.
To overcome this, grounded segmentation enables interactive workflows by prompting the segmentation model.
Such prompts can be spatial (points, bounding boxes)~\cite{Kirillov2023SegmentA,ravi2024sam,carion2025sam}, or annotated reference examples~\cite{wang2023seggpt,min2021hypercorrelation,butoi2023universeg}.
Open-vocabulary or concept segmentation \cite{wu2024towards,carion2025sam,xu2022groupvit,liu2025unveiling,ding2022open} enables to segment targets based on text containing categorical information like \textit{\enquote{(red) cars}}.
However, complex prompts like \textit{\enquote{red car in front of bus}} require a deeper understanding but enable more powerful applications.
Methods that can handle such referring expressions are studied in the field of referring image segmentation~\cite{ding2025multimodal}.

The development in this research area was strongly enabled by the RefCOCO dataset and its variants~\cite{kazemzadeh2014referitgame,yu2016modeling,mao2016generation,nagaraja2016modeling}.
By utilizing a two-player online game, these approaches added referring expressions to the COCO~\cite{lin2014microsoft} instance-segmentation dataset.
Another dataset for referring segmentation is LISA~\cite{lai2024lisa} with prompts requiring indirect reasoning. 
However, both datasets only cover images of natural scenes.

While other grounded segmentation approaches were already explored in specialized image domains ~\cite{ma2024segment,archit2025segment,piater2025prompt,wu2025medical,wong2025multiverseg,butoi2023universeg}, extending referring segmentation towards new domains remains difficult as referring expressions are missing.
To overcome this lack of data, recent work utilizes \vlms to generate referring expressions~\cite{wang2024unveiling,liu2025towards,hu2025groundingsuite,li2025aeroreformer}.
However, a large-scale study by Ma \etal~\cite{ma2025visionlanguage} evaluates multiple \vlms for this task on natural images and shows that a large portion of the generated expressions are ambiguous or even describe the wrong object.
That is especially a problem in specialized domains where \vlms additionally face a domain gap. 

In this work, we propose \emph{\spcl}, an approach for tuning a \vlm to generate more precise expressions to enhance 
finetuning of downstream referring segmentation models without requiring expensive human expressions. 
An overview of our method is depicted in \cref{fig:method}.
Similar to the describing player in the ReferItGame~\cite{kazemzadeh2014referitgame}, the \vlm takes an image with a segmentation map of a target object and generates a referring expression.
A subsequent referring segmentation model predicts a segmentation map given the generation.
The segmentation accuracy between the prediction and the ground-truth acts as a reward signal to tune the \vlm with reinforcement learning and as an additional loss term to bridge domain shifts of the segmentation model.
We hypothesize that our approach tunes the \vlm towards generating more precise referring expressions and therefore improved synthetic training data.
In turn, these enhanced training expressions should lead to improved accuracy of the downstream referring image segmentation model.

Extensive evaluations validate this expectation.
We apply \spcl on multiple \vlms and in multiple image domains, including industrial, microscopical, underwater, and aerial imagery.
The results show that our method leads to more precise expressions generated by the \vlms, as the evaluated segmentation models perform better when tested on the enhanced expressions instead of using off-the-shelf expressions for testing.
When fixing these enhanced expressions for testing, we also observe a significant improvement in segmentation accuracy when finetuning with our enhanced synthetic expressions compared to baseline approaches.
Our approach increases the segmentation accuracy (mIoU) by an average of \num{20} percentage points compared to segmentation models pretrained on natural images only without further finetuning.
Furthermore, we report an average increase of \num{11} percentage points over finetuning with off-the-shelf generated expressions.
\Cref{fig:teaser} visualizes the improvements of \spcl.

\section{Related Work}
\subsection{Referring Image Segmentation}
Referring Image Segmentation (RIS) is a type of grounded segmentation, in which the target object is specified by a referring expression \cite{ding2025multimodal}.
Contrary to open-vocabulary segmentation, where class names are used to perform a segmentation task \cite{xu2022groupvit,liu2025unveiling,ding2022open}, referring expressions are free-form textual prompts, which can contain additional information like shape, color, or position.
With that, referring segmentation models can identify one specific target object.
While the emerging direction of generalized referring segmentation also allows for none or multiple objects  \cite{liu2023gres,hu2023beyond,carion2025sam}, our work focuses on a single target.

For a single target, the most prominent dataset family is RefCOCO/+/g \cite{yu2016modeling,mao2016generation,nagaraja2016modeling}.
A simple two-player game was used to extend the instance-segmentation dataset COCO \cite{lin2014microsoft} with referring expressions \cite{kazemzadeh2014referitgame}.
The first player was shown the image with a highlighted object, and was required to provide a textual description, so that another player can identify the object in the image without the highlight.
Next to RefCOCO, the more challenging LISA dataset \cite{lai2024lisa} requires to reason about the referring expression.
These datasets are limited to natural images and the expressions are human written requiring a lot of human labor.
Utilizing \vlms could enable referring segmentation on specialized domains with much less human labor.

\subsection{\fvlms for Referring Expression Generation}
\fvlms (\vlms) \cite{liu2023visual,team2023gemini,hurst2024gpt} extend Large Language Models (LLMs) to include region-  \cite{youferret,wang2024cogvlm} and pixel-level visual understanding \cite{rasheed2024glamm,zhang2024groundhog}.
These models understand visual prompting like red circles, overlays and text \cite{yang2023set,yang2023dawn,yang2023fine,wan2024contrastive,ma2025visionlanguage}.
While this builds a strong foundation for generating expressions, Ma \etal~\cite{ma2025visionlanguage} find that \vlms are insufficient for referring expression generation.
According to their studies, all \vlms generate a large number of inaccurate referring expressions.
A third of the expressions generated by the best model
do not refer to the target sufficiently.

Existing work on synthesizing referring expressions with \vlms tackle this issue in different ways.
The GroundingSuite framework \cite{hu2025groundingsuite} removes generated expressions if a second trained model fails to identify the target object.
However, this approach is likely prone to removing hard and particularly informative examples.
Pseudo-RIS~\cite{yu2024pseudo} proposes an optimized sampling instead of the filtering step.
In contrast to these approaches working on natural images, AeroReformer~\cite{li2025aeroreformer} utilizes \vlms to generate expressions for aerial images, but the targets are object categories, rendering it an open-vocabulary approach. 

Instead of improving processing with filters or adjusted sampling, our approach enables referring segmentation on specialized domains by optimizing the \vlm  with reinforcement learning.
This enhances expression generation capabilities and bridges the domain gap of the \vlm towards specialized domains.

\subsection{Reinforcement Learning for \vlms}
Reinforcement Learning (RL) is a common technique for tuning LLMs and \vlms subsequent to self-supervised pre-training \cite{cao2024survey,liu2025reinforcement,lambert2024tulu,shao2024deepseekmath,ouyang2022training,pan2025medvlm,lai2025med}.
To align an LLM with human preferences, Ouyang \etal \cite{ouyang2022training} applies reinforcement learning from human feedback \cite{christiano2017deep}.
After training a reward model predicting preference scores for responses, it calculates the reward for generated completions in a reinforcement learning pipeline. 
In our case, the reward model is the downstream referring segmentation model.
Instead of predicting preference scores, this pretrained model provides the segmentation accuracy given the referring expression, which acts as a proxy for evaluating the referring quality of the generation \cite{ma2025visionlanguage}.

Recent work~\cite{yu2017joint,luo2017comprehension,huang2022unified,xiao2026pixvl} use similar reinforcement-based approaches to improve expression generation.
However, these methods use reinforcement learning in addition to supervised learning.
Furthermore, none of the approaches is evaluated on specialized domains. 
Our work tackles this gap to enable referring segmentation on specialized domains where human annotations require expert knowledge  making them even more expensive.
\section{Method}
\begin{figure}[tb]
    \centering
    \includegraphics[width=0.85\linewidth]{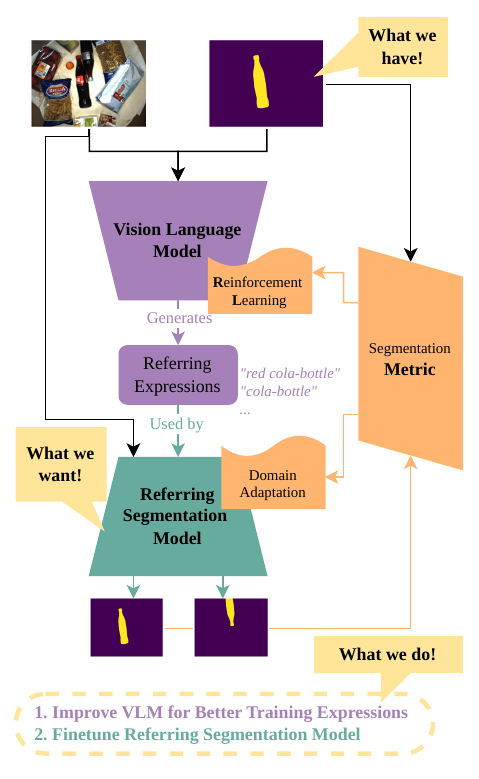}
    \caption{Our pipeline, \spcl, aligns \vlms with referring vision tasks. A \vlm generates referring expressions, which are used by a referring segmentation model to predict masks. The accuracies between the predicted and ground-truth segmentations act as reward signals for tuning the \vlm with RL towards generating more precise and useful synthetic training expressions.}
    \label{fig:method}
\end{figure}

Our goal is training a referring segmentation model on specialized domains.
In such domains, human referring expressions are often missing and costly.
Instead, we use expressions generated by \vlms.
To enhance these synthetic training expressions, we propose to leverage the to-be-trained segmentation model.
Our method, \spcl, uses reinforcement learning with rewards derived from the predicted segmentation to align the \vlm towards the vision downstream task.
\subsection{Task Definition}
Referring image segmentation is the task of segmenting a target object within an image described by a referring expression.
Specifically, let $I \in \mathbb{R}^{C \times W \times H}$ be an input image, $E = (w_1, \ldots, w_K)$ be an expression represented as token sequence from vocabulary $\mathcal{V}$
and let the output mask be denoted as  $ S \in \{0, 1\}^{W \times H} $, where $S_{i,j} = 1$ if pixel $(i,j)$ belongs to the referred object and $0$ otherwise. 
Our objective is to learn a mapping or referring segmentation model 
\begin{equation}
    \rsm: \mathbb{R}^{C \times W \times H} \times \mathcal{V}^{K} \rightarrow \{0,1\}^{W \times H}
\end{equation} 
that predicts the segmentation map for the referred object.
Hence, training $\rsm$ in a supervised manner requires triplets in the form of $(I,S,E)$.
However, in many image domains, referring expressions are missing while image-mask pairs $(I,S)$ are available.

Recent works~\cite{wang2024unveiling,liu2025towards,hu2025groundingsuite,li2025aeroreformer} replace real expressions with \vlm generated ones,
\begin{equation}
    E' = \egm(I,S) \in \mathcal{V}^{K},
\end{equation} and then train $\rsm$ with these triplets $(I,S,E')$.
However, Ma~\etal~\cite{ma2025visionlanguage} extensively evaluate the generated expression $E'$, showing that most referring expressions are ambiguous.
Our approach, despite having no ground-truth expressions, aims at improving the \vlm ($\egm$) to generate more precise referring expressions.
Using these as training data for the referring segmentation model should, in turn, increase the downstream segmentation accuracy.

\subsection{Reinforcement Learning for Referring Expression Generation}
To improve the generated referring expressions using only image-mask pairs $(I, S)$, \spcl tunes the \vlm ($\egm$) with reinforcement learning (RL) as shown in \cref{fig:method}.
While this approach aims at advancing the referring segmentation model $\rsm$, this model itself plays a crucial role for tuning the \vlm providing its training data.
Our method performs a referring segmentation to calculate a reward score for the generated referring expressions.
This approach builds upon common techniques for tuning LLMs towards specific downstream tasks~\cite{lambert2024tulu,ouyang2022training}, but also shares similiarities with the original ReferItGame~\cite{kazemzadeh2014referitgame}.
The \vlm acts as the describing player to provide the expression, the segmentation model aims at finding the target like the second player.

\paragraph{RL with GRPO}
As we do not have ground truth expressions, we enhance the \vlm with RL
which is a common practice to tune LLMs or \vlms towards complex tasks~\cite{cao2024survey,liu2025reinforcement,lambert2024tulu,shao2024deepseekmath,ouyang2022training,pan2025medvlm,lai2025med}.
In general, when applying RL to LLMs, the LLM is the policy which predicts tokens based on the given context.
By rewarding the responses of the LLM, RL steers the model towards generating answers with higher rewards.
While our method works with any RL algorithm for \vlms, we use the Group Relative Policy Optimization (GRPO)~\cite{shao2024deepseekmath} algorithm.
Within GRPO, the LLM generates $G$ responses,
\begin{equation}
    o_i \sim \pi_\theta(q), i\in\{1,\dots, G\},
\end{equation}
for each input query $q$.
By using a reward model, GRPO calculates for each response a reward score $r_i$, and the mean $\mu$ and standard deviation $\sigma$ on these rewards.
These group statistics act as a baseline estimation to calculate a normalized advantage $\hat{A}_{i,t} = \frac{r_i - \mu}{\sigma}$ for each response.
While some terms of the GRPO loss~\cite[Eq. (3)]{shao2024deepseekmath}, such as the KL divergence, prevent drastic changes from the original behavior, maximizing the following loss term
\begin{equation}
    \frac{\pi_{\theta}(o_{i,t} \mid q, o_{i,<t})}{\pi_{\theta_{\text{old}}}(o_{i,t} \mid q, o_{i,<t})} \hat{A}_{i,t}
\end{equation}
tunes the model to generate responses that lead to higher rewards. 

\paragraph{GRPO for Referring Expression Generation}
We use GRPO to tune $\egm$ towards generating more precise referring expressions with image-mask pairs $(I,S)$ only. 
First, $\egm$ generates for each pair $G=8$ expressions, \ie 
\begin{equation}
    E'_i = \egm(I,S).
    \label{eq:rlGen}
\end{equation}
These expressions are input into the referring segmentation model $\rsm$ to calculate segmentation maps
\begin{equation}
    S'_i=\rsm(I,E'_i).
    \label{eq:rlSeg}
\end{equation}
Then, we calculate the intersection over union (IoU), which is commonly used in referring image segmentation~\cite{ding2025multimodal}, on the predictions and ground truth masks $S$
\begin{equation}
    r_i = \text{IoU}(S'_i, S).
    \label{eq:rlIOU}
\end{equation}
These segmentation accuracies act as proxies for the referring quality of the generated expressions~\cite{ma2025visionlanguage}.
By using them as rewards, the \vlm is tuned within the GRPO framework towards generating more precise referring expressions.

\paragraph{Adapting the Segmentation Model}
The step of \cref{eq:rlSeg} performs a segmentation based on a generated referring expression $E'_i$ to calculate a reward indicating how precisely the expression identifies the target.
However, this step also depends on the segmentation model which is expected to face a domain shift.
That can also lead to poor segmentation predictions and, hence, distorted reward scores.
To overcome this domain gap, we adapt the segmentation model $\rsm$ simultaneously to the VLM.
Specifically, we use a weighted sum of the Dice and the Cross-Entropy Loss \cite{lai2024lisa} between the ground-truth and segmentations predicted from the \vlm expressions $E'$
\begin{equation}
    \mathcal{L} = \frac{1}{G} \sum_{i=1}^G w_{\text{Dice}}\mathcal{L}_{\text{Dice}}(S'_i, S) + w_{\text{CE}}\mathcal{L}_{\text{CE}}(S'_i,S).
    \label{eq:rlLoss}
\end{equation}

\paragraph{Random Cropping}
However, by training the segmentation model, referring to the target solely through its absolute position becomes possible.
While such attributes are allowed and also important for domains where objects appear visually similar, we use augmentations to prevent expressions containing only the absolute position of the target.
To be specific, our method applies random object-safe cropping $A_\text{rc}$ \cite{info11020125} to the image and mask for both models individually
\begin{equation}
\begin{aligned}
    (I_\text{EG}, S_\text{EG}) &= A_\text{rc}(I,S), \\
    (I_\text{RS}, S_\text{RS}) &= A_\text{rc}(I,S).
\end{aligned}
\end{equation}
Hence, the first value-pair is input for \cref{eq:rlGen}, while the input values in \cref{eq:rlSeg,eq:rlIOU,eq:rlLoss} change to $(I_\text{RS}, S_\text{RS})$ respectively.
In contrast to random flipping or rotational augmentations, cropping preserves relative positional information, like \textit{\enquote{left to \textellipsis}} or \textit{\enquote{above \textellipsis}}.

\subsection{Referring Image Segmentation Training}
With this RL-based approach we tune the \vlm towards generating more precise and enhanced referring expressions.
We hypothesize that using these expressions as synthetic training data for the referring segmentation model leads to improved segmentation accuracy.
Hence, after tuning $\egm$, the \vlm generates the synthetic training expressions.
We then finetune the segmentation model on these enhanced referring expressions.
This subsequent stage begins from RefCOCO-pretrained weights to enable a fair comparison against baseline approaches.
\section{Experiments}
We investigate the effectiveness of \spcl by comparing it against baseline approaches that also tackle referring image segmentation without human-written annotations.
A multitude of \vlms and instance-segmentation datasets from specialized image domains is selected to ensure valid conclusions.

\subsection{Experimental Design}
\paragraph{Datasets}
We evaluate our approach on four instance-segmentation datasets, covering domains of microscopical, underwater, aerial, and industrial imagery.
For the industrial setting, we use the \emph{MVTec D2S} dataset~\cite{follmann2018mvtec}.
This dataset contains grocery and everyday items of \num{60} categories.
For our experiments, we use the train and validation split, leading to more than \num{22000} objects in nearly \num{8000} images.
As a second dataset, we chose the \emph{ISAID} dataset~\cite{Xia_2018_CVPR,waqas2019isaid} with aerial images.
This dataset includes images with much more than $10$ visually very similar objects, for which unambiguous referring expression might not exist.
Hence, we exclude images containing \num{10} or more instances of the same class, and we also filter out instances smaller than \qty{0.5}{\percent} of the image.
This leaves \num{1735} instances for our experiments.
We further select the \emph{TrashCan~1.0} dataset \cite{hong2020trashcan,hong2020trashcds} to cover underwater images.
The more than \num{7000} images contain trash, flora, fauna, and ROVs as targets.
Finally, we use the \emph{EMParticles} dataset~\cite{yildirim2021bayesian} containing electron-microscopy images from various particles.
Noteworthy, one image contains only particles of one kind.
Here, we only use images with less than \num{16} targets, leading to \num{465} images with \num{1390} instances.
We split all datasets into a train, validation, and test set, containing \qty{70}{\percent}, \qty{10}{\percent}, and \qty{20}{\percent} respectively, and resize each image so that its largest side is \qty{512}{pixels}.

\paragraph{\fvlms}
To generate referring expressions,
we utilize three publicly available \vlms with similar parameter counts.
We choose Qwen2.5-VL and Qwen3-VL with three and two billion parameters, respectively \cite{qwen2.5-VL,bai2025qwen25vltechnicalreport,qwen3technicalreport}.
Furthermore, we select the Gemma 3 model with four billion parameters \cite{gemma_2025}.
All models have been instruction-tuned.
As an additional baseline, we use Pseudo-RIS~\cite{yu2024pseudo}, which modifies the sampling of \vlms to improve the generated expressions.

\paragraph{Referring Segmentation Model}
Consistent with the current state of the art~\cite{lai2024lisa,rasheed2024glamm,liu2025unipixel,huang2024deep,li2025sam3,yuan2025sa2va}, we use the pretrained Segment Anything Model (SAM)~\cite{Kirillov2023SegmentA} as a vision and segmentation backbone.
We conduct referring segmentation experiments with the Deep Instruction Tuning model (DIT) \cite{huang2024deep}.
DIT combines SAM with BERT~\cite{devlin2019bert} as a language backbone to generate language embeddings.
After applying a per-layer learnable linear transformation, these embeddings are fed into each layer of the ViT-b~\cite{dosovitskiy2020image} backbone of SAM.
We use the provided weights from DIT pretrained on the RefCOCO dataset within all  experiments.
For further insights, we use LISA~\cite{lai2024lisa} as another referring segmentation model.
It also utilizes SAM, but uses embeddings auto-regressively generated by a \vlm to benefit from reasoning capabilities.

\paragraph{Training Setup}
During the reinforcement learning phase, we tune the \vlm with LoRA~\cite{hu2022lora} ($r=4$) for \num{4000} training steps with a batch size of \num{16}.
This only requires training for approximately 12 hours on a single A100 GPU, enabling fast adaptation towards further specialized domains.
Furthermore, we use AdamW~\cite{loshchilov2017decoupled} as an optimizer with a learning rate of \num{2e-5}.
For finetuning DIT and LISA, we follow the orignal setups~\cite{huang2024deep,lai2024lisa}.
On DIT, we set $w_{\text{Dice}}=0.8$ and $w_{\text{CE}}=0.2$ and keep the language encoder frozen, as we do not intend to bridge a possible linguistic gap.
To ensure significance of findings and robustness against random effects, we repeat each segmentation training and evaluation with $5$ seeds.

\paragraph{Evaluation}
We compare \spcl from the perspective of the referring segmentation accuracy.
Similar to current work~\cite{lai2024lisa,ding2025multimodal}, we measure segmentation accuracy with mean Intersection over Union (mIoU) across all instances.

As we do not have access to large scale human-provided referring expression for extensive testing, we rely on proxy datasets
created from two sets of synthetic referring expressions:
one generated in an off-the-shelf setting (OTS, \ding{100}) by using the \vlms without any modification and one by our tuned \vlm with enhanced expressions (\ding{168}).
We use these resulting triplets of image, expressions, and instance masks, to finetune and test the downstream segmentation model.
To differentiate between the expression configurations, we use the following notation:
(\ding{55}$|$\ding{100}$|$\ding{168})\ding{213}(\ding{100}$|$\ding{168}), where the symbol before \ding{213} indicates the finetuning expressions and the latter symbol the testing expressions.
The symbol \ding{55} means that we do not finetune the segmentation model but instead use the pretrained DIT weights~\cite{huang2024deep}.

\subsection{Quantitative Results}
\begin{table*}[tb]
    \centering
    \sisetup{
        table-format=2.2(1.2),
        detect-weight=true,
        uncertainty-mode=separate, 
        detect-mode=true,
    }
    
    \caption{Referring segmentation accuracy measured as mIoU in percent with standard deviations across four datasets. 
    We compare using different expressions for finetuning and testing the referring segmentation model.
    The symbol before the \ding{213} indicates the finetuning expressions: \ding{55} - no finetuning, \ding{100} - finetuning with off-the-shelf expressions, \ding{168} - finetuning with enhanced expressions.
    The symbol after \ding{213} stands for the testing expressions.
    Our \spcl method (\color{highlight}\ding{168}\ding{213}\ding{168}\color{black}) is highlighted with blue color, and the best mIoU values for each \vlm with bold numbers.}
    \label{tab:results}
    
    \begin{tabular}{c|*{3}{>{\centering\arraybackslash}p{0.5cm}}|SSSS}
        \toprule
        \multicolumn{8}{c}{\ding{55}\; no finetuning \qquad \ding{100}\; off-the-shelf expressions \qquad \ding{168}\; enhanced expressions (ours)}  \\
        \midrule
        & \multicolumn{3}{c|}{Expressions} & & & & \\
        VLM & FT & \ding{213} & Test &  {EMParticles} & {ISAID} & {MVTec} & {TrashCan} \\
        \midrule
        Pseudo-RIS & \ding{55} & \ding{213} & \ding{100} & 14.46 \pm 1.29 & 06.57 \pm 0.83 & 34.63 \pm 0.57 & 18.41 \pm 0.37 \\
        \cite{yu2024pseudo} & \ding{100} & \ding{213} & \ding{100} & 06.73 \pm 2.35 & 06.64 \pm 0.85 & 64.44 \pm 0.64 & 57.91 \pm 0.46 \\
        \midrule
        \multirow[c]{5}{*}{\parbox{3cm}{\centering \gd \\ \cite{gemma_2025}}} & \ding{55} & \ding{213} & \ding{100} & 14.19 \pm 0.66 & 08.22 \pm 0.54 & 28.27 \pm 0.25 & 18.21 \pm 0.32 \\
         & \ding{100} & \ding{213} & \ding{100} & 05.54 \pm 0.73 & 07.49 \pm 0.94 & 42.49 \pm 0.72 & 48.26 \pm 0.41 \\
         & \ding{55} & \ding{213} & \ding{168} & 39.74 \pm 0.64 & 16.70 \pm 0.39 & 49.76 \pm 0.26 & 26.22 \pm 0.29 \\
         & \ding{100} & \ding{213} & \ding{168} & 30.79 \pm 6.13 & 24.77 \pm 3.61 & 56.70 \pm 1.13 & 46.89 \pm 1.08 \\
         & \textcolor{highlight}{\ding{168}} & \textcolor{highlight}{\ding{213}} & \textcolor{highlight}{\ding{168}} & \bfseries 42.37 \pm 2.53 & \bfseries 30.73 \pm 1.04 & \bfseries 69.84 \pm 0.26 & \bfseries 55.49 \pm 0.55 \\
        \midrule
        \multirow[c]{5}{*}{\parbox{3cm}{\centering \qd \\ \cite{qwen3technicalreport}}} & \ding{55} & \ding{213} & \ding{100} & 34.96 \pm 1.39 & 09.70 \pm 0.33 & 35.50 \pm 0.51 & 22.45 \pm 0.19 \\
         & \ding{100} & \ding{213} & \ding{100} & 34.55 \pm 3.41 & 11.37 \pm 0.87 & 56.96 \pm 0.74 & 57.26 \pm 0.80 \\
         & \ding{55} & \ding{213} & \ding{168} & 50.11 \pm 1.06 & 22.45 \pm 0.51 & 64.17 \pm 0.47 & 36.45 \pm 0.43 \\
         & \ding{100} & \ding{213} & \ding{168} & 51.82 \pm 1.98 & 31.32 \pm 1.64 & 79.20 \pm 1.28 & 62.51 \pm 0.59 \\
         &\textcolor{highlight}{\ding{168}} & \textcolor{highlight}{\ding{213}} & \textcolor{highlight}{\ding{168}} & \bfseries 59.96 \pm 1.20 & \bfseries 41.20 \pm 1.47 & \bfseries 88.96 \pm 0.30 & \bfseries 68.49 \pm 0.28 \\
        \midrule
        \multirow[c]{5}{*}{\parbox{3cm}{\centering \qz \\ \cite{bai2025qwen25vltechnicalreport}}} & \ding{55} & \ding{213} & \ding{100} & 17.30 \pm 2.77 & 07.80 \pm 0.59 & 29.31 \pm 0.32 & 15.87 \pm 0.31 \\
         & \ding{100} & \ding{213} & \ding{100} & 09.84 \pm 1.48 & 05.72 \pm 0.41 & 38.63 \pm 0.66 & 41.63 \pm 0.47 \\
         & \ding{55} & \ding{213} & \ding{168} & 46.31 \pm 0.37 & 18.17 \pm 0.26 & 59.12 \pm 0.20 & 25.90 \pm 0.41 \\
         & \ding{100} & \ding{213} & \ding{168} & 39.71 \pm 5.00 & 21.84 \pm 3.60 & 68.63 \pm 1.57 & 49.40 \pm 1.64 \\
         &\textcolor{highlight}{\ding{168}} & \textcolor{highlight}{\ding{213}} & \textcolor{highlight}{\ding{168}} & \bfseries 53.19 \pm 0.99 & \bfseries 36.13 \pm 2.45 & \bfseries 84.01 \pm 0.50 & \bfseries 64.85 \pm 0.55 \\
        \midrule
        \multicolumn{8}{c}{Evaluation with \textbf{LISA}~\cite{lai2024lisa} as segmentation model, but keeping DIT as reward model}\\
        \midrule
        \multirow[c]{5}{*}{\parbox{3cm}{\centering \qd \\ \cite{qwen3technicalreport}}} & \ding{55} & \ding{213} & \ding{100} & 40.85 \pm 0.83 & 12.84 \pm 0.47 & 50.71 \pm 0.16 & 37.34 \pm 0.47 \\
         & \ding{100} & \ding{213} & \ding{100} & 44.48 \pm 0.96 & 17.82 \pm 1.48 & 50.02 \pm 0.32 & 42.04 \pm 0.36 \\
         & \ding{55} & \ding{213} & \ding{168} & 53.90 \pm 0.56 & 19.90 \pm 0.31 & 75.29 \pm 0.23 & 48.38 \pm 0.25 \\
         & \ding{100} & \ding{213} & \ding{168} & 60.05 \pm 0.87 & 35.49 \pm 0.56 & 75.02 \pm 0.24 & 52.47 \pm 0.13 \\
         &\textcolor{highlight}{\ding{168}} & \textcolor{highlight}{\ding{213}} & \textcolor{highlight}{\ding{168}} & \bfseries 64.27 \pm 0.94 & \bfseries 38.70 \pm 0.68 & \bfseries 80.47 \pm 0.14 & \bfseries 53.95 \pm 0.18 \\
        \bottomrule
    \end{tabular}
\end{table*}

\begin{figure}[tb]
    \centering
    \includegraphics[width=0.95\linewidth]{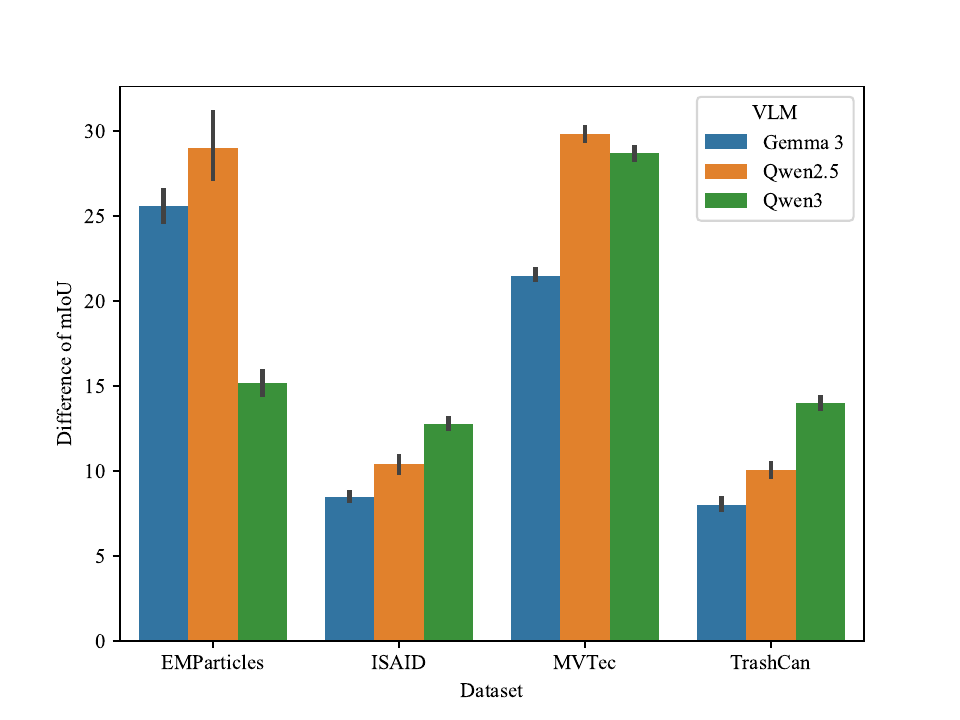}
    \caption{Absolute differences of testing the not finetuned segmentation model~\cite{huang2024deep} on the enhanced referring expressions (\ding{55}\ding{213}\ding{168}) compared to off-the-shelf expressions (\ding{55}\ding{213}\ding{100}). Higher values indicate better accuracies when testing on our enhanced expressions.}
    \label{fig:expImp}
\end{figure}

\Cref{tab:results} shows the mIoU metrics of all conducted experiments.
Best values are highlighted with bold text, suggesting improvements gained by our \spcl (\color{highlight}\ding{168}\ding{213}\ding{168}\color{black}).
In the following, we analyze several aspects in detail to inspect if our approach allows to enhance referring expressions generated by \vlms, and if these enhanced expressions finally lead to improved downstream segmentation accuracy.

\paragraph{\spcl Enhances Referring Expressions}
We evaluate the referring quality of the OTS and enhanced expressions by comparing the segmentation accuracies  \cite{ma2025visionlanguage} of the DIT model without finetuning (\ding{55}\ding{213}\ding{100} and \ding{55}\ding{213}\ding{168}).
\Cref{fig:expImp} visualizes the differences.
We observe better accuracies of the not finetuned DIT model on the \spcl expressions.
Most notable are these gains on MVTec and EMParticles with more than \num{20} percentage points improvement for most \vlms.
Furthermore, the accuracy on Pseudo-RIS expressions is on-par with OTS expressions but worse compared to using enhanced expressions.
From these insights we conclude that \spcl improves \vlms to generate more precise referring expressions.

\paragraph{\spcl Improves Referring Segmentation}
More importantly, do these enhanced expressions lead to better finetuning results of the downstream segmentation model? 
Before that, we analyze the effect of relying on OTS expressions for adapting the referring segmentation model towards specialized domains by comparing the first two rows of each \vlm (\ding{55}\ding{213}\ding{100} and \ding{100}\ding{213}\ding{100}). 
We observe some gains for MVTec and TrashCan but just minor or even no improvements for EMParticles and ISAID -- similarly visible for Pseudo-RIS. 
We hypothesize, that the domain gap to the latter two datasets presents additional challenges for the \vlms.
The resulting expressions lead then to insufficient training signals when finetuning the segmentation model.
Surprisingly, when testing the same segmentation models on enhanced expressions (\ding{100}\ding{213}\ding{168}), the accuracy on ISAID improves.
In general, the finetuned model shows better accuracies when tested on enhanced expressions (\ding{100}\ding{213}\ding{168}) compared to testing on OTS expressions (\ding{100}\ding{213}\ding{100}), despite being finetuned with the latter.
This again supports our claim that \spcl enhances expressions.

These improved expressions also act as better training data for finetuning the referring segmentation model.
Compared to DIT without finetuning (\ding{55}\ding{213}\ding{168}), our \spcl (\color{highlight}\ding{168}\ding{213}\ding{168}\color{black}) leads to improvements across all datasets. 
We observe on average improvements of \num{20} percentage points in absolute accuracy.
Based on the gains on EMparticles and especially ISAID, we conclude that \spcl effectively reduces the domain gap. 
\Cref{fig:teaser} visualizes these improvements along a comparison with OTS-expression-finetuning (\ding{100}\ding{213}\ding{168}), under fixed testing expressions (enhanced) on which all models show best accuracies.
As expected, we observe that finetuning with our enhanced expressions leads to better accuracies compared to finetuning with OTS expressions (\ding{100}\ding{213}\ding{168} and \color{highlight}\ding{168}\ding{213}\ding{168}\color{black}).
Especially in the case of \qz, we report absolute improvements close to \num{15} percentage points gained by \spcl across all datasets.
When averaging across all VLMs, the segmentation accuracies increase by \num{11} percentage points.
With these insights, we conclude that \spcl leads to better downstream referring segmentation accuracies.

Moreover, we observe that using expressions generated by \qd outperforms the other two \vlms, despite having the lowest parameter count.
Among the four datasets, the accuracy on MVTec is the highest.
On \qd expressions, we reach an mIoU score of \qty{88.96}{\percent}, 
indicating precise expressions and an outstanding segmentation accuracy. 

\paragraph{Beyond DIT Generalizability}
Additionally, we test whether \spcl overfits towards DIT as the reward model or improves the expressions for referring tasks in general.
Instead of comparing the expressions generated by \qd with DIT as a downstream segmentation model, we evaluate the different setups with LISA~\cite{lai2024lisa}.
The last rows of \cref{tab:results} contain the segmentation accuracies of LISA, showing similar patterns to testing with DIT.
First, LISA without finetuning shows better segmentation accuracy when testing on the enhanced expressions.
Second, finetuning LISA improves segmentation accuracy, with more notable improvements when finetuning with enhanced expressions.
Third, our proposed \spcl setup (\color{highlight}\ding{168}\ding{213}\ding{168}\color{black}) leads again to the best results.
While the improvements are stronger when testing with DIT, indicating a minor reward-model-bias, LISA benefits from the enhanced expressions as well.
With that, we conclude that \vlms finetuned with \spcl generate expressions that are generally superior for referring segmentation.

\subsection{Qualitative Results}
\begin{figure*}[tb]
    \centering
    \begin{subfigure}[b]{\textwidth}
        \centering
        \includegraphics[width=0.9\textwidth, trim=0cm 16mm 0cm 16mm, clip]{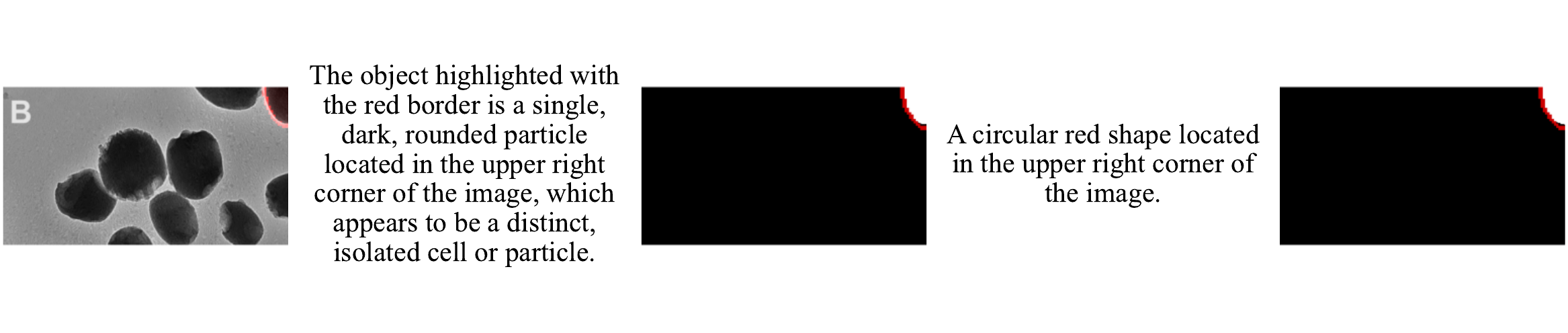}
        \caption{EMParticles}
        \label{sf:emp}
    \end{subfigure}
    \par\medskip
    \begin{subfigure}[b]{\textwidth}
        \centering
        \includegraphics[width=0.9\textwidth, trim=0cm 2mm 0cm 2mm, clip]{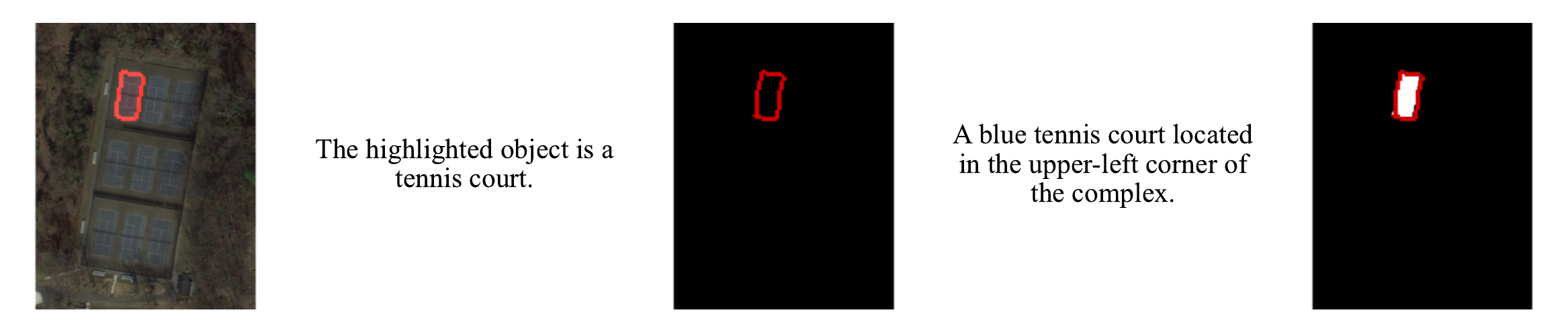}
        \caption{ISAID}
        \label{sf:isa}
    \end{subfigure}
    \par\medskip
    \begin{subfigure}[b]{\textwidth}
        \centering
        \includegraphics[width=0.9\textwidth, trim=0cm 1cm 0cm 1cm, clip]{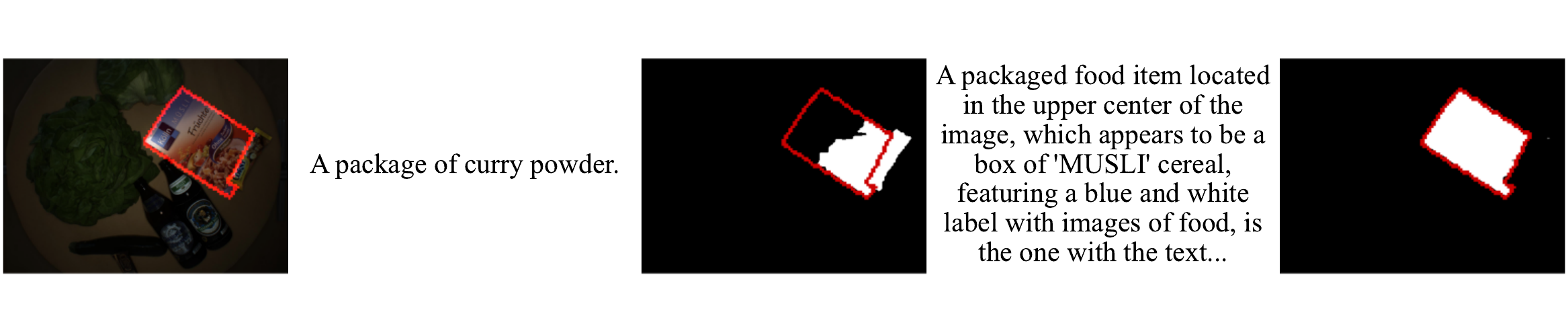}
        \caption{MVTec}
        \label{sf:mvt}
    \end{subfigure}
    \par\medskip
    \begin{subfigure}[b]{\textwidth}
        \centering
        \includegraphics[width=0.9\textwidth, trim=0cm 18mm 0cm 18mm, clip]{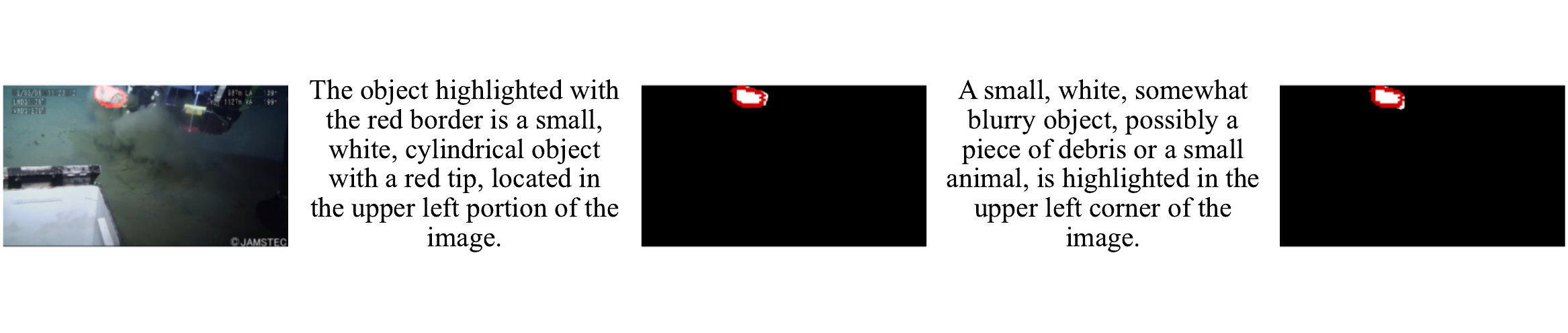}
        \caption{TrashCan}
        \label{sf:trc}
    \end{subfigure}
    \caption{Qualitative results when using \qd. 
    The leftmost column shows the input image. The following two columns show the OTS expression and the segmentation map when using this expression as prompt, after being finetuned on OTS expressions (\ding{100}\ding{213}\ding{100}). The last two columns display the results in the enhanced setting (\color{highlight}\ding{168}\ding{213}\ding{168}\color{black}).
    We highlight the target object with a red border in the input and both outputs.}
    \label{fig:qualitatively}
\end{figure*}

\Cref{fig:qualitatively} shows a random sample from each dataset and compares the referring expressions and the segmentation maps produced within the off-the-shelf setting (\ding{100}\ding{213}\ding{100}, lef) against the results gained by our approach (\color{highlight}\ding{168}\ding{213}\ding{168}\color{black}) for \qd.
\Cref{sf:emp,sf:trc}, containing examples from EMParticles and TrashCan, show similar looking segmentation maps as both models predict the correct object. 
However, the referring expressions differ.
The off-the-shelf \qd mentions the red border, which does not help identifying the target, and adds a wrong feature (\textit{\enquote{distinct, isolated cell}}) for EMParticles.
While the referring expression generated with the tuned \qd  still contains ambiguous descriptions like \textit{\enquote{circular red shape}} in the EMParticles case, on the TrashCan sample, tuning leads to unique features such as \textit{\enquote{small, white, somewhat blurry}}.
However, both enhanced expressions additionally contain absolute spatial cues.
In \cref{sf:isa,sf:mvt}, we see wrong segmentations of the off-the-shelf approach, but using the enhanced \vlm leads to correct segmentation masks.
The off-the-shelf expression on MVTec is wrong and, on ISAID, it describes the target correctly but not uniquely.
The tuned \vlm, on the other hand, generates expressions describing both targets more precisely.
While the ISAID example requires absolute positional information, the MVTec target is identifiable through additional visual descriptors.
In contrast to point or box prompts, segmentation models understanding these additional visual attributes enable to segment multiple images with just one textual prompt.

\subsection{Human Study}
As a final experiment, we evaluate whether the referring segmentation models work on human expressions despite being finetuned with \vlm-generated expressions.
\Cref{tab:humStudy} summarizes our findings after using a ReferItGame~\cite{kazemzadeh2014referitgame} to collect \num{26} and \num{44} human referring expressions for the MVTec and TrashCan dataset, respectively.

\begin{table}[tb]
    \centering
    \sisetup{
        table-format=2.1(1),
        uncertainty-mode = separate, 
        table-align-uncertainty=true
    }
    \caption{Segmentation accuracies (mIoU in percent) on small-scale test sets with human written expressions ($\mathcal{H}$) across segmentation models finetuned with off-the-shelf (\ding{100}) and our enhanced expressions (\ding{168}).} 
    \label{tab:humStudy}
    \begin{tabular}{c|ccc|SS}
        \toprule
        VLM & \multicolumn{3}{c|}{Expressions} & {MVTec} & {TrashCan} \\
        \midrule
        - & \ding{55} & \ding{213} & $\mathcal{H}$ & 49.8 & 24.8 \\
        \midrule
        \multirow[c]{2}{*}{\rotatebox{0}{Gemma 3}} & \ding{100} & \ding{213} & $\mathcal{H}$ & 56.3(8.9) & 51.2(2.5) \\
         & \ding{168} & \ding{213} & $\mathcal{H}$ & 53.0(4.8) & 51.5(3.3) \\
        \multirow[c]{2}{*}{\rotatebox{0}{\qd}} & \ding{100} & \ding{213} & $\mathcal{H}$ & 56.6(4.1) & 62.9(3.8)\\
         & \ding{168} & \ding{213} & $\mathcal{H}$ & 62.2(3.5) & 61.1(2.5) \\
        \multirow[c]{2}{*}{\rotatebox{0}{\qz}} & \ding{100} & \ding{213} & $\mathcal{H}$ & 50.2(5.3) & 47.4(3.7)\\
         & \ding{168} & \ding{213} & $\mathcal{H}$ & 63.5(3.3) & 64.7(3.6) \\
        \bottomrule
    \end{tabular}
\end{table}

Compared to the DIT model without finetuning, models finetuned with synthetic expressions show substantial improvements.
Especially finetuning with enhanced \qz expressions leads to accuracy improvements of \num{13.7} percentage points on MVTec and \num{39.9} on TrashCan.
When comparing both sets of finetuning expressions (\ding{100} and \ding{168}), we note better results on both datasets when finetuning with enhanced expressions from \qz.
However, enhancing \gd leads to slight improvements on TrashCan only, and enhanced \qd expressions show improvements only on MVTec.
However, given the low number of test cases and the high standard deviations, we cannot state that one set of finetuning expressions provides 
significantly better results than the other one.

The key insight from this user study is that despite being finetuned with expressions generated by \vlms, our referring segmentation models understand queries from real users and outperform a model trained on RefCOCO with real human expressions but on natural images only -- emphasizing the need to adapt referring segmentation models towards specialized domains once again.
\section{Conclusion}
We proposed \spcl{} -- a method that utilizes and adapts \vlms to generate synthetic training expressions. This allowed us to train referring image segmentation models on new image domains where human expressions for training are scarce and expensive.
Our work is motivated by observing limitations of off-the-shelf \vlms: when prompted to describe individual objects, the generated referring expressions can be ambiguous and, hence, less useful as training expressions for referring image segmentation models.
By directly utilizing the segmentation accuracy of the to-be-trained referring segmentation model as a reward signal, we enhanced \vlms towards generating more precise synthetic training expressions to replace the need for expensive human generated expressions.

We evaluated \spcl with multiple \vlms and on various instance-segmentation datasets covering industrial, microscopy, underwater, and aerial image domains.
We found that enhanced referring expressions already improve referring segmentation accuracy even without retraining segmentation models, only induced by improved specificity of expressions.
Even more important,
we observed that using our enhanced referring expressions for training the referring segmentation models leads to improvements in segmentation accuracy by an average of \num{20} percentage points compared to no finetuning.
In comparison to using off-the-shelf expressions for training, our approach increases segmentation accuracy by \num{11} percentage points on average.
Thus, we conclude that \spcl enables referring segmentation on specialized image domains without needing access to human expressions during training.

In consequence, we believe that our findings will play a strong contribution in enabling referring image segmentation in a large variety of application-specific image domains. 
Furthermore, we are excited to extend the idea of RL-based alignment to other vision tasks, as we believe that using other vision-centric models for reward calculation to adapt \vlms will improve their vision capabilities, and, in turn, will make them powerful data generation engines for tasks beyond referring image segmentation.

\bibliographystyle{apalike}
{\small
\bibliography{main}}

\end{document}